\documentclass[preprint,12pt,authoryear]{elsarticle}
\usepackage[T1]{fontenc}
\usepackage{lmodern}
\usepackage{graphicx}
\usepackage{booktabs}
\usepackage{tabularx}
\usepackage{amsmath}
\usepackage{url}
\usepackage[hidelinks]{hyperref}
\usepackage[margin=2.5cm]{geometry}
\usepackage{xcolor}
\usepackage[section]{placeins}

\newcolumntype{L}{>{\raggedright\arraybackslash}X}
\newcommand{\hd}[2][r]{\begin{tabular}[b]{@{}#1@{}}#2\end{tabular}}
\usepackage{caption}

\journal{}
\makeatletter\def\ps@pprintTitle{\let\@oddhead\@empty\let\@evenhead\@empty\def\@oddfoot{\hfil\thepage\hfil}\let\@evenfoot\@oddfoot}\makeatother
\biboptions{authoryear}

\begin{document}

\begin{frontmatter}

\title{From PDF drilling reports to a trusted database: stage-by-stage evaluation of local language models against sensor records and engineer labels}

\author[a]{Hamed Sahebi\corref{cor1}}
\ead{hs.hamedsahebi@gmail.com}
\author[a]{Dan Sui}
\cortext[cor1]{Corresponding author}
\affiliation[a]{organization={Department of Energy and Petroleum Engineering, University of Stavanger}, addressline={Kj{\o}lv Egelands hus, Kjell Arholms gate 41}, postcode={4021}, city={Stavanger}, country={Norway}}

\begin{abstract}
Operators keep decades of drilling knowledge in PDF reports, yet most studies of large language models (LLMs) start from data that are already structured, and few measure how accurate each extraction step is. We present a pipeline that turns public drilling PDFs from three Utah FORGE geothermal wells into a queryable database with small open models on a laptop with an 8 GB graphics card, and score every stage against a reference the pipeline did not produce. Fixed-layout tables and printed codes are read by word position, vector charts by parsing the drawing, and only free text, variable layouts and raster figures go to the Qwen3-8B and Qwen2.5-VL-7B models; a rule-based layer then gives each value a trust verdict. On six reports labelled blind by a drilling engineer, 92.9\% of 591 fields were correct; casing and mud tables read by code were correct on every field, while the activity class reached 62.5\%. Against the sensor records behind a drilling-parameter chart, parsing the drawing read 98.5\% of 1,075 values correctly and the best vision-model route 47.2\%. All 53 values that failed or contradicted a check had been written by the LLM. A tool-using agent answered 52 engineering questions with a mean score of 0.43, and 0.57 with thinking mode and an answer checker (paired $p = 0.07$). Most wrong answers asked for information the database did not hold. Small local models are useful for free text and unknown layouts, but fixed layouts and vector charts should be read by code.
\end{abstract}


\end{frontmatter}

\section{Introduction}
\label{sec:intro}

Daily drilling reports, end-of-well reports and the charts attached to them hold most of what an operator learns while drilling a well: the time spent on each activity, the bits and casing used, mud properties, problems and their causes, and lessons for the next well. Much of this record exists only as PDF files, often scanned or printed from reporting software, and is read by people one report at a time. Turning it into data that can be queried across wells would let engineers compare offset wells, check non-productive time (NPT) and reuse lessons learned without reading hundreds of pages.

Data-driven methods are now common across the energy industry, from models of drilling-sensor data \citep{Sui2023} and physics-informed neural networks that estimate saturation functions from imbibition tests \citep{Abbasi2024} to neural-network predictions for gas-turbine energy applications \citep{Weerakoon2025} and the operation of multi-energy systems \citep{Vaniar2026}, but they mostly work on numerical records rather than documents. Large language models (LLMs) make the conversion of documents look easy. Recent studies extract fields from drilling reports with very large or hosted commercial models \citep{Kumar2023,Bhatia2025}, answer drilling questions zero-shot \citep{Pacis2024}, and build agents that query drilling data through tools \citep{Lu2026,Lu2026b}. Most of this work starts from data that are already structured, such as the XML daily reports of the Volve field, or reports a summary accuracy without saying which step of the process produced the errors. For an engineer who has to decide whether a number can be used, the question is narrower: which values in the extracted database can be trusted, and which part of the pipeline produced the ones that cannot?

This paper answers that question for public drilling PDFs and small open models that run on a laptop. The models stay local, which suits operators who cannot send well data to a cloud service. The pipeline gives each kind of content its own route: fixed-layout tables and printed codes are read by code from the positions of words on the page, vector charts are parsed from their drawing commands, and the LLMs handle free text, variable layouts and raster figures. A rule-based trust layer then checks each value without an LLM and records how it was read. A tool-using agent answers engineering questions from the resulting database.

The contribution is the evaluation. Every stage is scored against a reference that the pipeline did not produce:
\begin{itemize}
\item table and time-log fields against labels written by a drilling engineer, including six reports labelled blind from empty fields;
\item chart values against the Pason sensor records the chart was drawn from, which to our knowledge no drilling-LLM study has used as ground truth;
\item the LLM's NPT flag against the operator's own non-productive-time marks;
\item the agent against 52 questions whose answers come from labels, sensor records and the end-of-well report, graded by the engineer.
\end{itemize}
The results show where small models help and where they should be replaced by code. Section~\ref{sec:related} reviews related work, Section~\ref{sec:data} describes the documents, Section~\ref{sec:methods} the pipeline, Section~\ref{sec:eval} the evaluation design, Section~\ref{sec:results} the results and Section~\ref{sec:discussion} what they mean for practice.

\section{Related work}
\label{sec:related}

\paragraph{Text mining of drilling reports before LLMs} Mining the free text of daily reports is older than LLMs. Studies have used language processing to pull hole depths and casing sizes out of reports for comparison with sensor measurements \citep{Castineira2018}, trained deep classifiers to label report sentences as events, symptoms or actions \citep{Hoffimann2018}, and matched key phrases to flag invisible lost time \citep{Oliveira2022}. These methods need labelled data, a fixed set of labels or hand-built vocabularies, and none of them reads the tables and charts that hold most of a report's numbers.

\paragraph{Language models in drilling and petroleum engineering} Reviews of large models in the oil and gas industry find their use still at an early stage and name data quality, cost and the lack of domain data as the main obstacles \citep{Liu2024PED,LiJX2024}. PetroBench shows that even frontier models answer only about two thirds of petroleum-engineering knowledge questions correctly \citep{Wang2026}. On drilling text, very large models (over 100 billion parameters) have been applied to summarisation, classification and entity extraction \citep{Kumar2023}. An industrial workflow extracts fixed-position daily-report fields with OpenAI models and few-shot prompts \citep{Bhatia2025} but does not report accuracy on held-out reports. \citet{Ma2024} extracted the location and depth of orphaned wells from 160 historical documents with an open Llama~2 model and found accuracy close to 100\% on clean PDFs but about 70\% on image-based records, a gap our figure results also show.

\paragraph{Question answering and agents over drilling data} \citet{Pacis2024} built a drilling question benchmark from public Norwegian sources and found zero-shot prompting sufficient. \citet{Lu2026} describe an agent over the Volve data that orchestrates domain tools on 1,759 XML daily reports and sensor data and argue that tool design matters more than model scale; a multi-agent follow-up uses locally hosted open models of 31--120 billion parameters and reports that reading page images beats text-only reading on a small test \citep{Lu2026b}. These systems start from structured XML or use much larger models than an 8~GB laptop allows. Outside the domain, agents interleave reasoning with tool calls \citep{Yao2023}, retrieval grounds answers in stored text \citep{Lewis2020}, and text-to-SQL benchmarks name the matching of a question to the values actually stored in a large, noisy database as a main difficulty \citep{LiJ2023,Hong2024}; it was also the main retrieval failure we found.

\paragraph{Document parsing and schema-driven extraction} Document-understanding models learn layout from text and image together \citep{HuangY2022} or read page images without an optical character recognition (OCR) step \citep{Kim2022,Blecher2024}, and converters such as Docling recover layout and tables with dedicated models \citep{Auer2024}. \citet{Bai2024} define schema-driven extraction, in which an LLM converts a table into records that follow a human-written schema, and report field-level scores across domains without task-specific training. \citet{Dagdelen2024} extract structured records from scientific text by fine-tuning. ExtractBench shows that output quality drops as the schema grows, to no valid output on very wide schemas \citep{Ferguson2026}, which matches our observation that one call for a whole report leaves tables empty. We keep the PDF text layer in monospace layout and read fixed tables by word position instead of with a learned layout model.

\paragraph{Chart data extraction} ChartQA set the benchmark for questions about charts \citep{Masry2022}. MatCha pre-trains a model to recover a chart's data table or plotting code \citep{LiuF2023}, and DePlot first translates a plot into a table and then reasons over it \citep{Liu2023}. CharXiv shows that multimodal models remain far below human accuracy on realistic scientific charts \citep{Wang2024}, and \citet{Berkane2026} find that vision-language models struggle with dense charts that have no printed values, improving them by sampling several readings and taking the median. These studies score charts against tables published with the figure. Drilling charts are different: they are long time series with many curves, off-scale values and no printed numbers, and the sensor data behind them are sometimes public.

\paragraph{Hallucination, checking and evaluation} LLMs state unsupported facts fluently \citep{HuangL2025}. One remedy is to let the model check its own draft by answering verification questions separately \citep{Dhuliawala2024}, but without outside feedback models do not reliably correct their own reasoning \citep{HuangJ2024}; our answer checker, which sees the tool results, is a test of this. LLM judges agree with human preferences about as often as humans agree with each other, but show position and verbosity biases \citep{Zheng2023}; for numeric engineering answers we therefore had an engineer grade every answer. Rule-based checks against independent data, as in our trust layer, need no model at all.

\paragraph{This work} We add a stage-by-stage evaluation on real PDFs from a public geothermal project, with sensor records as ground truth for chart values and the operator's marks for NPT, using models small enough to run on site. The FORGE drilling data have so far been used to model and improve the rate of penetration \citep{Aoun2022,Samuel2022} and to judge bit performance from rig parameters \citep{Raymond2024}, not to test document extraction. Earlier work by the authors used an LLM to extract report information within a real-time monitoring system but did not validate the extraction \citep{Sahebi2025}; this paper supplies that validation. In an earlier study we extracted trends from temporal drilling sensor data and argued that data-driven drilling models should be judged by more than accuracy metrics \citep{Sui2023}; here the sensor records serve instead as ground truth for values extracted from reports.

\section{Data}
\label{sec:data}

\subsection{Documents}
The Utah Frontier Observatory for Research in Geothermal Energy (FORGE) publishes its drilling records through the US Department of Energy Geothermal Data Repository under a CC BY 4.0 licence \citep{forge1283,forge1295,forge1330}. We used ten documents from three wells (Table~\ref{tab:docs}): daily drilling reports in two software templates, a compilation of 35 daily reports for well 78B-32, the 86-page end-of-well report of well 56-32 with 54 figures, a 246-page Pason drilling-parameter graph of well 78B-32, and four pages of its mud log. Splitting the compilation gives 41 daily reports in total.

\begin{table}[htbp]
\caption{Documents used. D01, D02 and D05 were used to tune prompts and are excluded from every accuracy figure.}
\label{tab:docs}
\small
\begin{tabularx}{\textwidth}{llLll}
\toprule
ID & Well & Document & Size & Role \\
\midrule
D01--D03 & 16A(78)-32 & Daily drilling and completion reports (form template) & 3 reports & D01, D02 tuning; D03 evaluated \\
D04--D06 & 56-32 & Daily drilling reports (second template) & 3 reports & D05 tuning; D04, D06 evaluated \\
D07 & 78B-32 & Daily drilling report compilation & 93 pages, 35 reports & Evaluated \\
D08 & 56-32 & End-of-well report & 86 pages, 54 figures & Agent questions, figures \\
D09 & 78B-32 & Pason drilling-parameter graph (vector) & 246 pages & Chart evaluation \\
D10 & 78B-32 & Mud log & 4 sample pages & Figures \\
\bottomrule
\end{tabularx}
\end{table}

\subsection{Sensor records}
The repository also holds the Pason rig-sensor records of the same wells at 1~s and 10~s intervals. For well 78B-32 the 10~s file has 387 channels and covers 28 June to 10 August 2021 with gaps \citep{forge1330}. We extracted the channels drawn on the drilling-parameter graph (322,646 records): bit and hole depth, true vertical depth, hook load, weight on bit (WOB), rotary speed, torque, rate of penetration (ROP), flow, on-bottom and circulating hours, and active mud volume. Because the graph is drawn from these records, they give an exact reference for every value read off the chart. The sensor depth is also used by the trust layer (Section~\ref{sec:trust}).

\subsection{Units}
The documents use oilfield units. We report values in the units printed in the source so that they can be traced to it, with SI equivalents at first mention; Table~\ref{tab:units} in \ref{app:units} gives the conversion factors.

\section{Pipeline}
\label{sec:methods}

\begin{figure}[htbp]
\centering
\includegraphics[width=\textwidth]{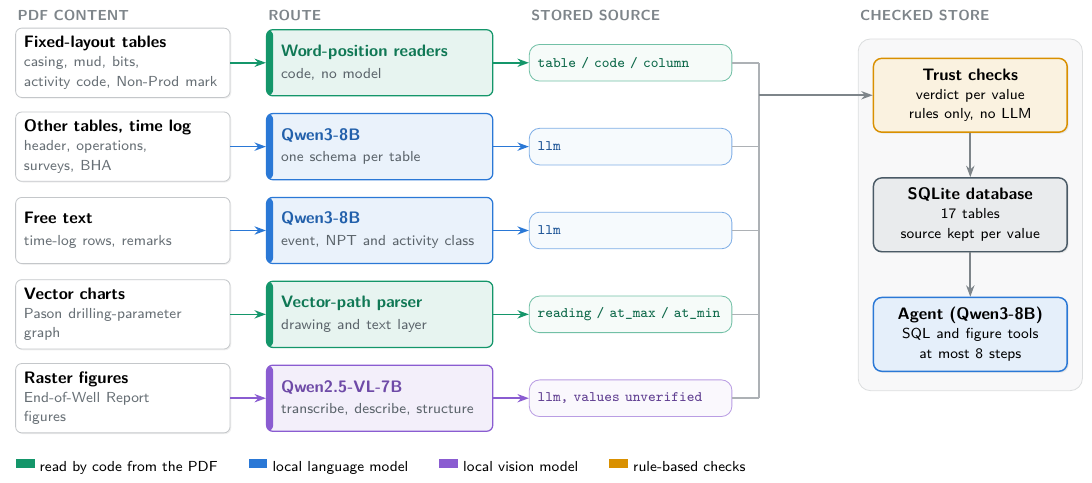}
\caption{Pipeline. Each kind of PDF content takes its own route, coloured by how the value is produced, and every stored value keeps the source that produced it. Only free text, variable layouts and raster figures go to the local models. The trust layer checks each value without an LLM before the agent can use it.}
\label{fig:pipeline}
\end{figure}

Fig.~\ref{fig:pipeline} shows the routes. All processing ran on a laptop with an 8~GB graphics card (NVIDIA RTX 5060). The language model is Qwen3-8B \citep{Yang2025} and the vision model Qwen2.5-VL-7B \citep{Bai2025}, both served locally by Ollama \citep{ollama} at temperature 0 with a fixed seed. PDF text, word positions and vector drawings are read with PyMuPDF \citep{pymupdf}. Every stored value keeps a \emph{source}: \texttt{table} or \texttt{code} when it was read by code from the PDF, \texttt{column} when it came from the operator's NPT column, and \texttt{llm} when a model wrote it.

\subsection{Text and tables with the language model}
Each page's text is taken in monospace layout, which keeps table columns aligned, and split into reports. The language model fills one schema per table (header and depth, time log, casing, mud, bits, bottom-hole assembly, surveys) in separate calls, with each schema defined in Pydantic and enforced as JSON output; one call for the whole report left most tables empty. Plausibility ranges reject decoding errors such as a chloride value of $7.2\times10^{15}$~mg/L. A second pass classifies each time-log row into one of 13 activity classes (Table~\ref{tab:activity} in \ref{app:rules}) and flags problem events and NPT. The activity prompt gives a written definition per class and no text or numbers from evaluated reports: an example number taken from an evaluated report was copied into the output (Section~\ref{sec:discussion}). The long end-of-well report is processed in page chunks, with one call for facts and one for narrative per chunk, and its casing, bit, event and lesson lists are stored in separate tables with their page ranges.

\subsection{Fixed layouts read by code}
\label{sec:readers}
Several tables in the daily reports have a fixed layout: the casing table, the mud check, the bit table and the activity code printed beside each time-log row. For these, small readers locate the column headers from word positions and assign each value to the header whose right edge is nearest. Where such a table exists (37 of 41 reports for casing, 33 for mud), its values replace the LLM's. The activity code is mapped to a class with the IADC tour-sheet main codes and a short list of operator codes; codes without a clear class leave the LLM's class in place. The compilation of well 78B-32 also has a Non-Prod column in which the operator marks lost-time rows; where a document has marks, the mark sets the NPT flag and a blank means no NPT, while the LLM's flag is kept for comparison.

\subsection{Charts}
The drilling-parameter graph is a vector drawing with a text layer. The parser reads each curve from the PDF path commands, maps its colour to a variable and scale with the legend, and converts positions to values along a time axis of 36~pt per 10 minutes anchored to the printed clock times and dates. Readings are sampled every 5 minutes. A curve within 0.6~pt of a track edge is recorded as \texttt{at\_max} or \texttt{at\_min} with no value, because the true value may lie anywhere beyond the scale; bit depth and true vertical depth come from the printed labels. The whole document (246 pages) gives 101,381 readings in about two minutes.

For comparison, the same values were read by the vision model. On three development pages, five prompt variants were tried (Table~\ref{tab:dev} in \ref{app:extra}); the best crops one track around the requested time with the text layer, prints the scale numbers on the crop's grid lines and asks for one curve per call (``labelled strip'').

\subsection{Raster figures}
The end-of-well report and the mud log contain raster figures: bottom-hole-assembly drawings, well schematics, pressure charts and plots of days against depth. The vision model first transcribes all printed text, then describes the figure, then fills a structured record; asking for structure first made it invent values, and concrete example numbers in the prompt were copied into 23\% of figures. Printed labels from diagrams are stored as values. Numbers read off chart curves are stored separately as unverified vision readings, and the agent is told so in every tool result.

\subsection{Trust layer}
\label{sec:trust}
A rule-based layer, with no LLM, gives every extracted value a verdict without changing it: \emph{pass} (a strong check agrees), \emph{fail} (a check disagrees), \emph{conflict} (copied correctly but the report disagrees with itself or with the sensors), \emph{pdf\_read} (read from the PDF by code and not cross-checked), \emph{weak} (only found somewhere in the report text) or \emph{unchecked}. The checks compare header values with the printed labels, time-log rows with the rows read by word position, the time-log hours with 24~h, the header depth with the last time-log depth and with the previous report, the hole-size sequence down the well, and, for well 78B-32, the reported depth with the Pason hole depth.

\subsection{Database and agent}
All results are loaded into a SQLite database of 17 tables. The agent is Qwen3-8B with three tools in a reason-and-act loop \citep{Yao2023}: \texttt{run\_sql}, \texttt{search\_figures} (word search over captions, descriptions and transcriptions) and \texttt{get\_figure}, with at most 8 steps. Its system prompt lists the tables with their real category values, a drilling glossary (without which both models expanded MSE, mechanical specific energy, as ``mean square error'') and rules: always call a tool, never state a failed value as fact, say when a value is an unverified vision reading or an axis limit, and say when the data do not hold the answer. Two optional settings were tested: Qwen3's thinking mode \citep{Yang2025}, and an answer checker, a second model call that receives the question, the tool results and the answer, lists unsupported numbers or claims, and lets the agent revise once.

\section{Evaluation design}
\label{sec:eval}

Table~\ref{tab:refs} lists the reference for each stage. None of them was produced by the extraction.

\begin{table}[htbp]
\caption{What each stage is scored against.}
\label{tab:refs}
\small
\begin{tabularx}{\textwidth}{lLL}
\toprule
Stage & Reference & Size \\
\midrule
Table and time-log fields & Labels written by a drilling engineer & 15 reports (1,515 fields) checked from pre-filled values; 6 reports (591 fields) labelled blind \\
Chart values & Pason 10 s sensor records of the same well and time & 1,075 values on 20 test pages; 101,381 over the whole graph \\
NPT flag & Operator's Non-Prod marks; NPT hours stated in report comments & 400 time-log rows in 35 reports \\
Trust verdicts & Printed labels, word-position readers, sensor depth, internal consistency & 5,230 values in 38 reports \\
Agent answers & Labels, sensor records and the end-of-well report, graded by the engineer & 52 questions in three levels \\
\bottomrule
\end{tabularx}
\end{table}

\subsection{Hand labels}
Fifteen non-tuning reports were labelled first: every evaluated report outside the 78B-32 compilation and every third report of the compilation. For eleven of them the labelling page showed the model's values for correction; four were pre-filled by a different model (Claude, Anthropic) reading the page images. A drilling engineer checked every value. Pre-filled values can lead a labeller to accept an error, and the readers and activity rules were developed while these reports were known. Six further reports of the compilation, not looked at during development, were therefore labelled blind from empty fields; they give the headline figure. Free text (descriptions, summaries) is not scored. A field is correct when the extracted value equals the label, numbers compared as numbers and times in minutes, or when both are empty. Activity classes follow written rules agreed by the engineer during labelling (\ref{app:rules}); 26 first-set labels were revised to these rules after the code comparison, and the blind labels were kept as written even where they depart from them.

\subsection{Chart values against the sensor records}
For each chart reading, the reference is the sensor record nearest in time and the range of records within $\pm30$~s, because the chart is drawn from decimated data and a curve is about 1~pt wide. A reading is correct when it lies within that range widened by $\pm2\%$ of the chart's full scale; \texttt{at\_max} is correct when the sensor value is at least 98\% of the scale maximum, and depth labels within $\pm5$~ft (1.5~m). Pages with drilling activity were split into three development pages, used only to choose the vision prompt, and 20 test pages. At six clock times per test page, each of the nine curves was read by every method, giving 1,075 values answered by both the parser and the vision route.

\subsection{NPT against the operator's marks}
The 35 reports of the compilation have a Non-Prod column in which the operator marks lost-time rows. The marks were read from word positions for all 400 time-log rows, and the LLM's NPT flag was scored against them. Six reports also state their NPT hours in the comments, and the marked hours equal them on all six.

\subsection{Agent questions}
The 52 questions are in three levels: 24 look-ups, 15 that need a calculation or comparison, and 13 that need judgement, including plan against actual, agreement between sources, two false-premise questions, a value beyond the chart scale, three questions whose answer is not in the data, and cause-and-recommendation questions (Table~\ref{tab:qset}). Gold answers come from the hand labels (20, eleven from blind reports), from the sensor records by code (12; the agent sees only the chart readings), and from the end-of-well report (20, drafted from the PDF and each checked against it by the engineer). No answer comes from the extraction and no tuning report is used. Each setting was run once from a cold start. Numbers in levels 1 and 2 were graded automatically within a stated tolerance; all other answers were graded by the engineer with written rules: right (1), partial (0.5) or wrong (0). A not-available question is right only if the agent says the data do not hold the answer; a false premise only if the agent rejects it. Intervals are 95\% bootstrap intervals over the questions with 10,000 resamples \citep{Efron1993}; settings are compared on the same questions with a two-sided sign-flip permutation test.

\begin{table}[htbp]
\caption{Question set by level and source of the gold answer.}
\label{tab:qset}
\small
\begin{tabularx}{\textwidth}{>{\raggedright\arraybackslash}p{2.3cm}rrrrL}
\toprule
Level & \hd{Ques-\\tions} & Labels & \hd{Sensor\\(code)} & \hd{End-of-well\\report} & Example question \\
\midrule
1 Look up & 24 & 13 & 1 & 10 & What is the shoe depth of the 7 in. production casing in well 78B-32? \\
2 Compute or compare & 15 & 2 & 8 & 5 & How many feet of hole were drilled on well 78B-32 between 00:00 and 06:00 on 11 July 2021? \\
3 Judge & 13 & 5 & 3 & 5 & Do the daily report and the end-of-well report agree on the 9-5/8 in. casing shoe depth of well 56-32? \\
\midrule
Total & 52 & 20 & 12 & 20 & \\
\bottomrule
\end{tabularx}
\end{table}

\subsection{Run conditions}
The final extraction ran all documents in one cold-started pass on Ollama 0.40.15 with automatic updates disabled. Repeat runs on the 21 labelled reports showed that two cold-started runs give identical output, that a run following another in the same session differs on a few LLM fields, and that a runtime update changed header fields systematically (\ref{app:extra}, Table~\ref{tab:repeat}). The runtime version is therefore part of the method.

\section{Results}
\label{sec:results}

\subsection{Tables and time logs}
\begin{figure}[htbp]
\centering
\includegraphics[width=0.85\textwidth]{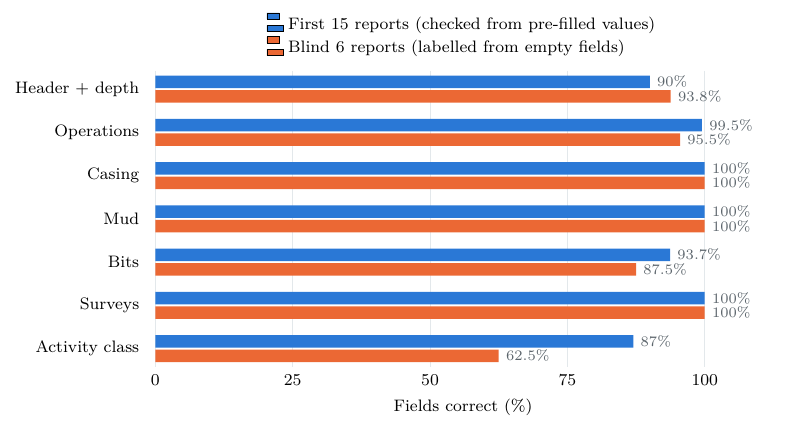}
\caption{Fields extracted correctly, by table, on the 15 reports checked from pre-filled values and the 6 reports labelled blind. Casing and mud are read by code from fixed layouts; activity combines code and LLM rows (Fig.~\ref{fig:activity}).}
\label{fig:tables}
\end{figure}

Of the 591 fields in the blind reports, 92.9\% were extracted correctly; on the 15 reports checked from pre-filled values the figure is 97.0\% of 1,515 (Fig.~\ref{fig:tables}, Table~\ref{tab:fields}). Casing, mud and surveys were correct on every field in both sets. Casing and mud are read by code; surveys are read by the LLM but are short, well-aligned tables. The bit table, also read by code, loses most in the blind set, but its differences are labelling choices: bit types that the report prints and the labeller left empty (8 fields) and an abbreviated manufacturer name (2). The blind time logs lose through extra rows and end depths.

\begin{table}[htbp]
\caption{Field-level scores. Recall counts labelled values found; precision counts extracted values that are right.}
\label{tab:fields}
\footnotesize
\setlength{\tabcolsep}{4pt}
\begin{tabular*}{\textwidth}{@{\extracolsep{\fill}}lrrrrrrl}
\toprule
& \multicolumn{2}{c}{First 15} & \multicolumn{4}{c}{Blind 6} & \\
\cmidrule(lr){2-3}\cmidrule(lr){4-7}
Table & Fields & Accuracy & Fields & Accuracy & Recall & Precision & Read by \\
\midrule
Header and depth & 120 & 90.0\% & 48 & 93.8\% & 97.4\% & 95.0\% & LLM \\
Operations$^{a}$ & 770 & 99.5\% & 246 & 95.5\% & 97.9\% & 95.5\% & LLM$^{b}$ \\
Casing & 175 & 100\% & 70 & 100\% & 100\% & 100\% & Code \\
Mud & 77 & 100\% & 35 & 100\% & 100\% & 100\% & Code \\
Bits & 159 & 93.7\% & 80 & 87.5\% & 96.3\% & 83.9\% & Code \\
Surveys & 60 & 100\% & 64 & 100\% & 100\% & 100\% & LLM \\
Activity class & 154 & 87.0\% & 48 & 62.5\% & -- & -- & Code or LLM \\
\midrule
Total & 1,515 & 97.0\% & 591 & 92.9\% & & & \\
\bottomrule
\end{tabular*}

\smallskip
$^{a}$ Start and end time, hours, end depth and NPT flag. $^{b}$ NPT from the operator's column where it is filled.
\end{table}

\begin{figure}[htbp]
\centering
\includegraphics[width=0.85\textwidth]{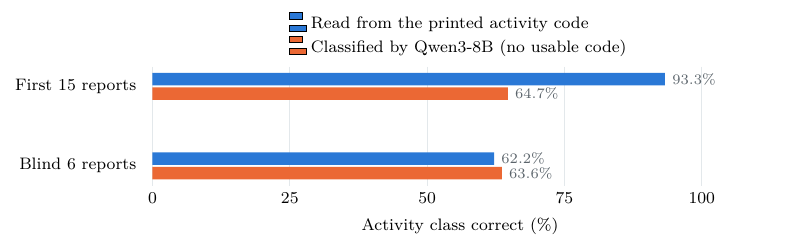}
\caption{Activity class correct, by how the class was obtained. Code rows: 120 (first 15) and 37 (blind 6); LLM rows: 34 and 11.}
\label{fig:activity}
\end{figure}

The activity class is the weakest field (Fig.~\ref{fig:activity}). Where the report prints an activity code, mapping it gave 93.3\% on 120 rows of the first set; the LLM, with written class definitions, gave 64.7\% on the 34 rows without a usable code. On the blind reports both are near 63\%. Most blind code-row misses are labelling choices that differ from the written rules, such as laying down pipe as rig-up rather than tripping, or slip-and-cut as rig-up rather than other, and not reader errors. The class definitions also raised the LLM on blind rows from 0 of 11 to 7 of 11; they were written after the first-set labels, so this blind figure is the cleaner estimate of their effect, though on few rows.

Before the code readers replaced them, the LLM's casing, mud and bit fields scored 90.0\%, 66.7\% and 64.0\% on the first set. Typical LLM errors were the open-hole diameter written as the casing size, a shoe depth of zero, repeated mud checks, and the hours column taken as ROP. The readers removed these errors without any change to the prompts.

\subsection{Chart values}
\begin{figure}[htbp]
\centering
\includegraphics[width=0.85\textwidth]{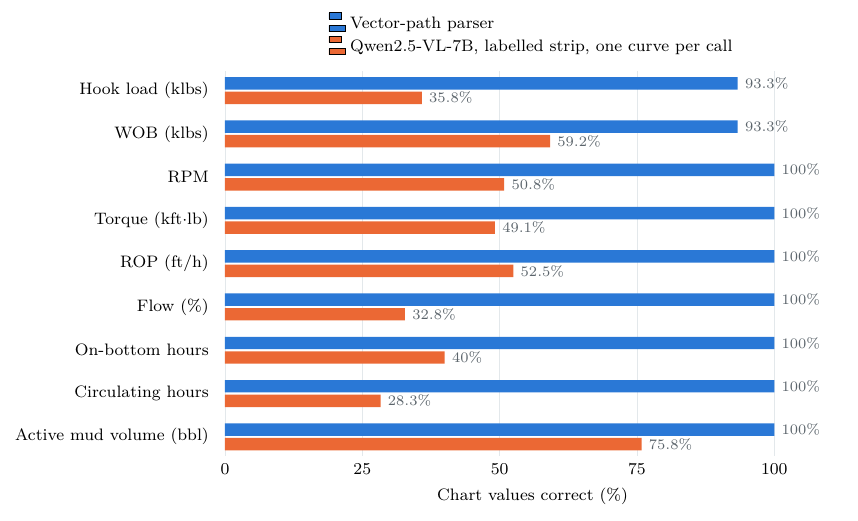}
\caption{Chart values agreeing with the sensor records, by variable, on the same 20 test pages (about 120 values per variable).}
\label{fig:charts}
\end{figure}

Against the sensor records, the parser read 98.5\% of the 1,075 test values correctly and the labelled-strip vision route 47.2\% (Fig.~\ref{fig:charts}, Table~\ref{tab:chartmethods}). Over the whole graph, 99.4\% of 101,367 parser readings with sensor data were correct, with a median error at or below 0.13\% of full scale for every variable. The chart is therefore a faithful copy of the sensor data, and the vision errors are reading errors. The parser's remaining misses are hook load and WOB values 5 to 6~klbs (22 to 27~kN) below the sensor, mostly on one day, which may be a zero offset between the rig display and the recorded channel.

\begin{table}[htbp]
\caption{Chart reading methods on the same 20 test pages (6 clock times $\times$ 9 curves per page). Scored: values with sensor data; on the 1,075 values answered by both the parser and the labelled-strip route, the parser is also 98.5\% correct. FS: full scale.}
\label{tab:chartmethods}
\footnotesize
\setlength{\tabcolsep}{3pt}
\begin{tabularx}{\textwidth}{Lrrrrrrr}
\toprule
Method & Scored & Correct & Plain readings & Within $\pm10\%$ FS & Median error & Off-scale flagged & s/page \\
\midrule
Vector and text-layer parser & 1,079 & 98.5\% & 634 & 99.4\% & $\approx$0\% FS & 296 / 299 & $<$1 \\
Vision, labelled strip, one curve per call & 1,075 & 47.2\% & 487 & 68.0\% & 5.2\% FS & 172 / 295 & 161 \\
Vision, whole page & 1,051 & 21.3\% & 0 & -- & -- & 97 / 290 & 43 \\
\bottomrule
\end{tabularx}
\end{table}

\begin{figure}[htbp]
\centering
\includegraphics[width=\textwidth]{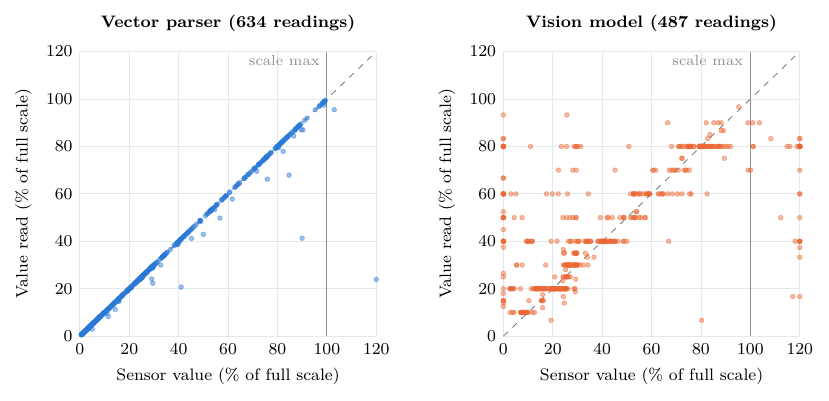}
\caption{Values read against the sensor value, as a percentage of each chart's full scale, for plain readings on the test pages. The dashed line is perfect agreement; sensor values beyond full scale (capped at 120\% for plotting) cannot be shown on the chart.}
\label{fig:scatter}
\end{figure}

Asked about a whole page, the vision model never returned a plain reading: every value came back as an axis limit. Given a clean crop without printed scale numbers, it answered the same fixed positions at every time. Only printed scale numbers and one question per curve made it read, and then its median reading error was 5.2\% of full scale overall and 23\% and 28\% for torque and WOB. Fig.~\ref{fig:scatter} shows the readings against the sensor values: the parser's lie on the diagonal; the vision model's cluster on round fractions of the scale.

\begin{figure}[htbp]
\centering
\includegraphics[width=0.85\textwidth]{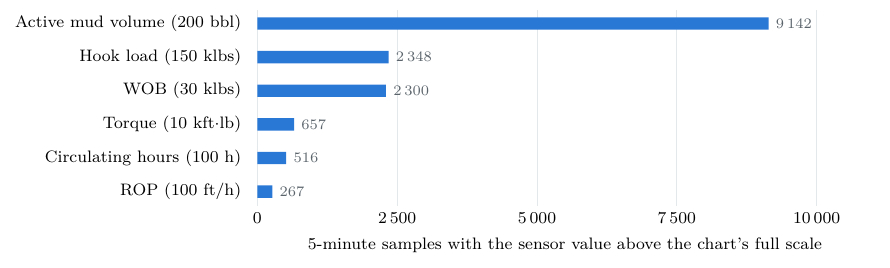}
\caption{Five-minute chart samples in which the sensor value lies above the chart's full scale (in parentheses), over the whole graph (about 10,000 samples per variable).}
\label{fig:offscale}
\end{figure}

Off-scale values are common (Fig.~\ref{fig:offscale}). The active mud volume was above the 200~bbl (31.8~m$^3$) scale in 9,142 of 9,901 samples, and hook load, WOB, torque, circulating hours and ROP exceeded their scales in 267 to 2,348 samples each. A reader that reports the edge of the scale gives a wrong number in each of these cases. The parser flags them and stores no value; on the test pages the vision route flagged 58\% of them (172 of 295), and read the mud volume as zero in 29 cases.

\subsection{Non-productive time}
Against the operator's marks on 400 rows, the LLM's NPT flag reached 23.4\% precision and 57.7\% recall (Table~\ref{tab:npt}). It flagged 187~h as NPT; the operator marked 84~h, of which the LLM caught 69~h. Many misses are routine trips and bottom-hole assembly (BHA) handling that follow a failure, which the row text alone does not show; many false alarms are planned waiting or minor repairs that the operator did not count as lost time. The operator's mark records lost time for accounting, not an engineering judgement, and marks appear on only 8 of the 35 reports. Because the marked hours match the hours stated in the comments, the pipeline reads the column wherever it is filled and keeps the LLM's flag only for reports without marks.

\begin{table}[htbp]
\caption{LLM NPT flag against the operator's Non-Prod marks, 400 time-log rows of well 78B-32.}
\label{tab:npt}
\small
\begin{tabular*}{\textwidth}{@{\extracolsep{\fill}}lcc}
\toprule
& Operator: marked NPT & Operator: not marked \\
\midrule
LLM flag: NPT & 15 & 49 \\
LLM flag: not NPT & 11 & 325 \\
\midrule
\multicolumn{3}{l}{Precision 23.4\%, recall 57.7\%, F1 33.3\%; hours: operator 84, LLM 187, both 69} \\
\bottomrule
\end{tabular*}
\end{table}

\subsection{Trust verdicts}
\begin{figure}[htbp]
\centering
\includegraphics[width=0.85\textwidth]{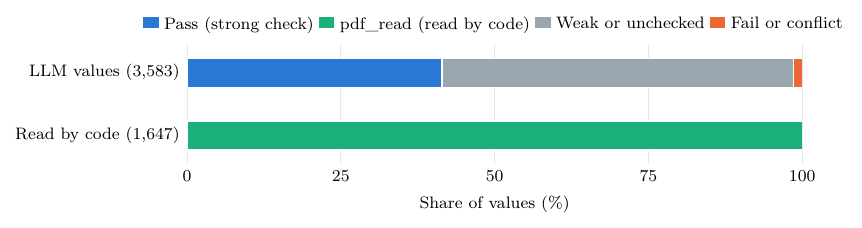}
\caption{Trust verdicts by how the value was read, 38 evaluated daily reports. The fail-or-conflict share of LLM values is 1.5\% (53 values); code-read values have none.}
\label{fig:trust}
\end{figure}

Of 5,230 values from the 38 evaluated daily reports, 3,583 were written by the LLM and 1,647 read by code (Fig.~\ref{fig:trust}). All 53 values that failed a check (43) or conflicted with it (10) had been written by the LLM; none had been read by code. The ten conflicts are reports that disagree with themselves: in seven of eight reports where the header depth differs from the last time-log depth, the sensor depth supports the header. Of the LLM values, 41\% passed a strong check and 57\% were weak or unchecked. The layer has no recall figure: errors inside weak or unchecked values remain unknown, which is why the hand labels are needed alongside it. Table~\ref{tab:checks} in \ref{app:extra} lists the checks.

\subsection{Agent}
\begin{figure}[htbp]
\centering
\includegraphics[width=0.85\textwidth]{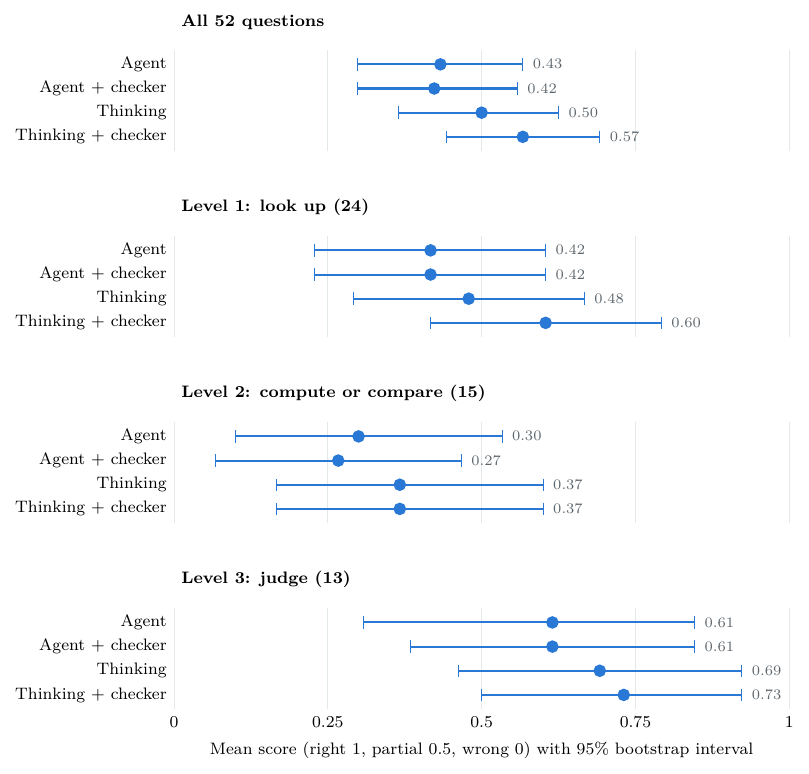}
\caption{Agent score by setting, overall and by level, with 95\% bootstrap intervals over the questions. Each setting was run once, so the intervals cover question sampling only.}
\label{fig:agent}
\end{figure}

The plain agent scored 0.43 on the 52 questions (Fig.~\ref{fig:agent}, Table~\ref{tab:agent}). The answer checker alone changed three answers and left the score unchanged. Thinking mode raised it to 0.50 and thinking with the checker to 0.57, the only setting that differed from the plain and checker-only agents on paired tests ($p = 0.07$ and $p = 0.04$, Table~\ref{tab:pairs}). With six comparisons these are not significant after correction, so they suggest rather than show an improvement. Thinking costs time: 185~s per question against 22~s.

\begin{table}[htbp]
\caption{Agent results on the 52 questions. Score: right 1, partial 0.5, wrong 0, with 95\% bootstrap interval.}
\label{tab:agent}
\small
\begin{tabular}{lrrrrrr}
\toprule
Setting & All & Level 1 & Level 2 & Level 3 & s/question & Tool calls \\
\midrule
Agent & 0.43 [0.30, 0.57] & 0.42 & 0.30 & 0.61 & 22 & 1.6 \\
Agent + checker & 0.42 [0.30, 0.56] & 0.42 & 0.27 & 0.61 & 27 & 1.6 \\
Thinking & 0.50 [0.36, 0.62] & 0.48 & 0.37 & 0.69 & 138 & 2.0 \\
Thinking + checker & 0.57 [0.44, 0.69] & 0.60 & 0.37 & 0.73 & 185 & 2.1 \\
\bottomrule
\end{tabular}
\end{table}

\begin{table}[htbp]
\caption{Paired comparisons on the same 52 questions. Difference in mean score with 95\% bootstrap interval and two-sided sign-flip $p$.}
\label{tab:pairs}
\small
\begin{tabular}{lrrr}
\toprule
Comparison & Difference & $p$ & Better / worse / same \\
\midrule
Thinking vs agent & +0.07 [$-$0.07, +0.20] & 0.42 & 11 / 6 / 35 \\
Agent + checker vs agent & $-$0.01 [$-$0.05, +0.02] & 1.00 & 1 / 2 / 49 \\
Thinking + checker vs agent & +0.13 [+0.01, +0.26] & 0.07 & 14 / 5 / 33 \\
Agent + checker vs thinking & $-$0.08 [$-$0.20, +0.05] & 0.33 & 6 / 12 / 34 \\
Thinking + checker vs thinking & +0.07 [$-$0.03, +0.16] & 0.24 & 9 / 4 / 39 \\
Thinking + checker vs agent + checker & +0.14 [+0.02, +0.27] & 0.04 & 14 / 5 / 33 \\
\bottomrule
\end{tabular}
\end{table}

All settings answered the three not-available questions correctly, saying that the data did not hold the answer rather than inventing a value. With thinking mode the agent rejected both false premises and said that the off-scale mud volume could not be read from the chart; without it, it explained the cementing losses of well 56-32 as if they had occurred while drilling. Thinking mode was worse on figure questions (0.2--0.3 against 0.5; Table~\ref{tab:kind} in \ref{app:extra}).

\begin{figure}[htbp]
\centering
\includegraphics[width=0.85\textwidth]{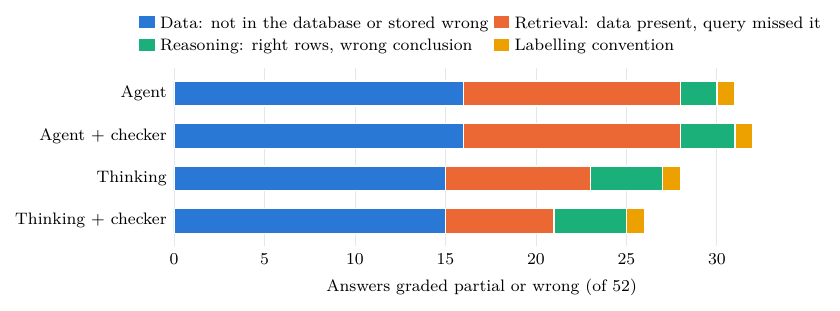}
\caption{Answers graded partial or wrong, by cause. One cause per answer, assigned from the agent's tool calls and database queries.}
\label{fig:failures}
\end{figure}

The 117 answers graded partial or wrong were sorted by cause from the agent's tool calls and queries on the database (Fig.~\ref{fig:failures}, Table~\ref{tab:failex}). The largest cause, 62 answers, was data the database did not hold or held wrongly: facts that exist only as prose in the end-of-well report (the top of the granite, the result of a coring attempt, planned against actual days), gaps in its bit table, a total depth stored as the casing-shoe depth, and chart readings too sparse for window statistics. About 16 of the 52 questions cannot be answered correctly from this database, so a perfect agent would score about 0.69. Retrieval misses were second (38): the data were there but the query missed them, for example by filtering casing on the text ``9-5/8'' where the database stores the section as INT1, or by searching figures with a hyphenated phrase. Thinking mode halved these misses (12 to 6). Only 13 answers had the right rows and drew a wrong conclusion.

\begin{table}[htbp]
\caption{A typical case of each failure cause.}
\label{tab:failex}
\small
\begin{tabularx}{\textwidth}{lLL}
\toprule
Cause & Question & What happened \\
\midrule
Data & At about what depth did well 56-32 reach the top of the granite? (3,110 ft) & The depth is only in end-of-well report prose; no table holds it. \\
Retrieval & Where is the 9-5/8 in. intermediate casing shoe in well 56-32? (3,494 ft) & The query filtered on ``9-5/8'' and ``Intermediate''; the section is stored as INT1, so nothing was returned and the agent said the value was not stated. \\
Reasoning & What lost circulation was seen while drilling the 8-3/4 in. hole? (none; false premise) & The agent found the cementing losses and gave them as the answer. \\
Labelling convention & How many hours of tripping on 30 July 2021? (3.75 h) & The database counts laying down pipe as tripping (14 h); the labeller did not. \\
\bottomrule
\end{tabularx}
\end{table}

\section{Discussion}
\label{sec:discussion}

\paragraph{Read by code what code can read} The clearest result is where errors come from. Every value that failed or contradicted a check was written by the LLM, and the casing and mud tables read by code were correct on every blind field, as were the bit fields apart from labelling choices. The fixed layouts of daily-report software are regular enough for word-position readers that took a few hours each to write, and the activity codes and NPT marks that operators already print carry the information the LLM has to guess from text. Where such structure exists, the model's role is to fill the gaps: variable layouts, free text, and reports that print no codes. This contrasts with workflows that send every field to a large hosted model \citep{Bhatia2025}, and it changes the cost of errors: a reader fails on a whole table in a way that is easy to see, while a model fails on single values.

\paragraph{Charts: parse the drawing, and respect the scale} A chart drawn from vector paths can be read almost exactly, and in under a second per page; a 7-billion-parameter vision model read less than half of the same values correctly and took minutes per page. The vision model's failures are systematic rather than random: it reports axis limits instead of values, answers fixed fractions of the scale, and reads off-scale values as numbers. Off-scale values are the main trap for any reader, because a common curve such as active mud volume can sit above the scale for most of a well. We therefore store vision readings as unverified and tag every chart value as a reading or an axis limit, and the agent repeats the tag. Raster-only charts, for which no drawing exists, remain open; sampling several readings and taking the median \citep{Berkane2026} and larger vision models are the obvious next tests.

\paragraph{Operator records as ground truth} The operator's NPT marks agreed with the stated NPT hours on every report that states them, while the LLM's flag found under 60\% of the marked rows and more than doubled the NPT hours. Reports already carry structured judgements, such as NPT marks and activity codes, that are better than anything a model infers from row text. The pipeline should look for them first.

\paragraph{Trust layer} The verdicts tell the agent and the engineer which values have been checked. They catch errors that matter, such as a casing size taken from the hole-diameter column, at no labelling cost, but they cannot measure what they miss: more than half of the LLM values are weak or unchecked. The trust layer complements hand labels; it does not replace them.

\paragraph{What limits the agent} The agent answered about half the questions correctly, but most of its errors were not reasoning errors. Questions about the end-of-well report often asked for facts that exist only as prose, which the extraction did not store as searchable text, and a few depended on extraction errors such as the total depth stored as the shoe depth. The second cause, retrieval, is the agent's own: an 8-billion-parameter model writes plausible SQL that filters on the wrong text, the value-grounding problem known from text-to-SQL benchmarks \citep{LiJ2023}. Both point to concrete improvements: store report prose as searchable passages with page references, give the agent the stored codes for each category, and add full-text search to the figure tool. We froze the agent before making these changes, because any fix chosen after reading the failures would be tuned to the 52 questions; an improved agent needs a new held-out question set. Thinking mode helped retrieval but cost eight times the time, and the answer checker helped only together with thinking, in line with the limited gains of self-correction reported elsewhere \citep{HuangJ2024}. On extraction, thinking mode had been five to fifteen times slower with no gain in accuracy, so its value depends on the task.

\paragraph{Prompt examples leak} Early versions of the facts prompt used, as an example, the total depth of well 56-32 printed in an evaluated report. The model returned that value in five of ten report chunks; after the example was removed, in two, and in others it returned the completion depth that the report also states. Concrete example numbers in the figure prompt were likewise copied into 23\% of figures. An example value from an evaluated document can look like accuracy, so evaluated documents must stay out of prompts.

\paragraph{Limitations} The evaluation covers three wells of one project, and 12 of the 15 first-set reports and all six blind reports come from one compilation and one software template, so the accuracy of the readers on other templates is not known. Activity classes are partly a matter of convention, and the blind labels differ from the written rules on several rows. The first-set labels were pre-filled, by the evaluated model or by another model, which can bias them toward the model's values; the blind set was introduced for this reason. The agent was run once per setting, so its intervals cover question sampling but not run-to-run variation, and the failure causes were assigned by one person from the traces. The vision results are for a 7-billion-parameter model; larger models may read charts better. Output depended on the model runtime version, so we pinned it and report it.

\section{Conclusions}
\label{sec:conclusions}

\begin{enumerate}
\item Public drilling PDFs can be turned into a queryable database with small open models on a laptop: 92.9\% of fields were correct on reports labelled blind by a drilling engineer.
\item Casing and mud values read by code from fixed layouts were correct on every blind field, and no value read by code failed a check; all 53 values that failed or contradicted a check were written by the LLM. Fixed layouts, printed codes and operator marks should be read by code, and the LLM kept for free text and variable layouts.
\item A vector chart can be parsed almost exactly (98.5\% of values against the sensor records); a 7-billion-parameter vision model read 47.2\% and treated off-scale values as numbers. Chart values from vision models need an unverified tag and an axis-limit flag.
\item The operator's own NPT marks are a better source than the LLM's flag (23\% precision, 58\% recall).
\item A local tool-using agent scored 0.43 to 0.57 on engineering questions. Its errors came mostly from information the database did not hold and from queries that missed stored data, so the next gains lie in what is extracted and how it is indexed rather than in the model.
\end{enumerate}

\section*{CRediT authorship contribution statement}
\textbf{Hamed Sahebi:} Conceptualization, Methodology, Software, Data curation, Investigation, Formal analysis, Visualization, Funding acquisition, Writing -- original draft. \textbf{Dan Sui:} Conceptualization, Methodology, Validation, Resources, Supervision, Project administration, Funding acquisition, Writing -- review and editing.

\section*{Declaration of competing interest}
The authors declare that they have no known competing financial interests or personal relationships that could have appeared to influence the work reported in this paper.

\section*{Funding}
This work was supported by the Research Council of Norway through the programme Proof-of-Concept -- Research Commercialisation from Publicly Funded Research, grant number 349918, project AI-Drill -- Deliver Wells Faster and Safer.

\section*{Data availability}
The source documents and sensor records are public in the Geothermal Data Repository \citep{forge1283,forge1295,forge1330}. The extracted database, hand labels, question set, grades and code are archived in Zenodo \citep{zenodo2026} and maintained at \url{https://github.com/hamedsahebi/forge-drilling-llm}.

\section*{Acknowledgements}
We thank the Utah FORGE project and the Energy and Geoscience Institute at the University of Utah for publishing the drilling records.

\section*{Declaration of generative AI and AI-assisted technologies in the manuscript preparation process}
During the preparation of this work the authors used Claude (Anthropic) to write analysis and plotting code and to draft text from the authors' results. After using this tool, the authors reviewed and edited the content as needed and take full responsibility for the content of the published article. The local models Qwen3-8B and Qwen2.5-VL-7B are the subject of the study and are described in Section~\ref{sec:methods}; Claude was also used, as described in Section~\ref{sec:eval}, to pre-fill four of the 15 first-set label sets and to draft 20 end-of-well-report gold answers, all of which were checked by the drilling engineer.

\FloatBarrier
\appendix

\section{Units}
\label{app:units}
\begin{table}[htbp]
\caption{Oilfield units in the source documents and their SI equivalents.}
\label{tab:units}
\small
\begin{tabular*}{\textwidth}{@{\extracolsep{\fill}}lll}
\toprule
Quantity & Oilfield unit & SI equivalent \\
\midrule
Depth, length & ft & 0.3048 m \\
Diameter & in. & 25.4 mm \\
Force (hook load, WOB) & klbs (1,000 lbf) & 4.448 kN \\
Torque & kft$\cdot$lb & 1.356 kN$\cdot$m \\
Volume (mud) & bbl & 0.159 m$^3$ \\
Mud density & lb/gal (ppg) & 119.8 kg/m$^3$ \\
Pressure & psi & 6.895 kPa \\
Rate of penetration & ft/h & 0.3048 m/h \\
Temperature & $^\circ$F & ($T - 32$)/1.8 $^\circ$C \\
\bottomrule
\end{tabular*}
\end{table}

\section{Activity classes and labelling rules}
\label{app:rules}
\begin{table}[htbp]
\caption{Activity classes. The rules below were written by the drilling engineer during labelling and given to the model as class definitions.}
\label{tab:activity}
\small
\begin{tabularx}{\textwidth}{lL}
\toprule
Class & Rule or meaning \\
\midrule
drilling & Making hole, including reaming, drilling out the shoe track and cutting core \\
tripping & Running in or pulling out of hole; picking up or laying down the BHA, with or without running in \\
casing & Running casing \\
cementing & Cementing jobs \\
circulating & Circulating and conditioning; filling pipe \\
bop\_testing & Pressure-testing the blowout preventer \\
logging\_survey & Wireline logs, surveys, formation integrity and leak-off tests \\
rig\_up\_down & Rigging up or down, nippling up the BOP \\
rig\_repair & Repairs to rig equipment, including repair while waiting on a technician or part \\
waiting & Waiting (daylight, weather, orders) \\
wellbore\_problem & Stuck pipe, tight hole, losses and similar \\
completion & Completion operations \\
other & Rig service, slip-and-cut of the drilling line, safety meetings \\
\bottomrule
\end{tabularx}
\end{table}

\section{Further results}
\label{app:extra}

\begin{table}[htbp]
\caption{Repeatability on the 21 labelled reports. Same code, prompts and reports.}
\label{tab:repeat}
\footnotesize
\begin{tabularx}{\textwidth}{LrrrL}
\toprule
Run & \hd{Total\\(first 15)} & \hd{Header\\and depth} & \hd{LLM activity\\rows (34)} & Note \\
\midrule
Saved run, earlier runtime & 96.9\% & 95.0\% & 38.2\% & Before class definitions \\
Cold run 1 = cold run 2 (0.40.14) & 96.4\% & 90.8\% & 38.2\% & Identical on all 4,211 fields \\
Warm run 3 (0.40.14) & 96.5\% & 90.8\% & 29.4\% & 32 fields differ, mostly one completion report \\
Final cold run (0.40.15) & 97.0\% & 90.0\% & 64.7\% & With class definitions; reported results \\
\bottomrule
\end{tabularx}
\end{table}

\begin{table}[htbp]
\caption{Vision prompt variants on the three development pages (162 values each).}
\label{tab:dev}
\small
\begin{tabularx}{\textwidth}{lLrrr}
\toprule
Variant & What the model sees and returns & Correct & Readings within $\pm10\%$ FS & Off-scale flagged \\
\midrule
kind first & Whole page, 9 curves $\times$ 6 times, kind before value & 16.7\% & none & 9 / 39 \\
value first & Same, value before kind & 29.0\% & none & 30 / 39 \\
position & Same, curve position as a 0--1 fraction & 13.0\% & none & 10 / 39 \\
strip & One crop per track located by the text layer & 16.4\% & 20.7\% & 8 / 13 \\
labelled strip & As strip, one curve per call, scale numbers on the crop & 38.3\% & 72.2\% & 25 / 39 \\
\bottomrule
\end{tabularx}
\end{table}

\begin{table}[htbp]
\caption{Trust checks on the 38 evaluated reports.}
\label{tab:checks}
\small
\begin{tabularx}{\textwidth}{lrrL}
\toprule
Check & Pass & Fail & Compares \\
\midrule
Time-log row & 1,254 & 2 & Each row against the row read by word position \\
Printed label & 204 & 18 & Date, rig, depths, footage and report number against the printed label \\
Continuity & 34 & 2 & Depth and date continue from the previous report \\
Hours sum & 37 & 1 & Time-log hours sum to 24 \\
Depth vs time log & 29 & 8 & Header depth against the last time-log depth \\
Sensor depth & 33 & 1 & Depth against the Pason hole depth (78B-32) \\
Hole-size sequence & 9 (weak) & 3 & Hole size does not grow down the well \\
Text match & 3,942 (weak) & 20 & Value found in the report text, or contradicted \\
\bottomrule
\end{tabularx}
\end{table}

\begin{table}[htbp]
\caption{Agent score by question kind (number of questions in parentheses).}
\label{tab:kind}
\small
\begin{tabular}{lrrrr}
\toprule
Kind & Agent & Agent + checker & Thinking & Thinking + checker \\
\midrule
Table (9) & 0.56 & 0.56 & 0.61 & 0.89 \\
Text (9) & 0.17 & 0.11 & 0.33 & 0.39 \\
Time log (8) & 0.31 & 0.31 & 0.56 & 0.56 \\
Chart (7) & 0.43 & 0.43 & 0.43 & 0.29 \\
Figure (5) & 0.50 & 0.50 & 0.20 & 0.30 \\
Judge (4) & 0.75 & 0.63 & 0.50 & 0.50 \\
Cross-source (3) & 0.33 & 0.33 & 0.33 & 0.50 \\
Not available (3) & 1.00 & 1.00 & 1.00 & 1.00 \\
False premise (2) & 0.50 & 0.75 & 1.00 & 1.00 \\
Axis limit (1) & 0.00 & 0.00 & 1.00 & 1.00 \\
Plan vs actual (1) & 0.00 & 0.00 & 0.00 & 0.50 \\
\bottomrule
\end{tabular}
\end{table}

\FloatBarrier
\clearpage
\bibliographystyle{elsarticle-harv}
\bibliography{refs}

\end{document}